\documentclass[10pt,twocolumn,letterpaper]{article}

\usepackage{wacv}              % To produce the CAMERA-READY version
\usepackage{multirow}
\definecolor{wacvblue}{rgb}{0.21,0.49,0.74}
\usepackage[pagebackref,breaklinks,colorlinks,allcolors=wacvblue]{hyperref}

\def\wacvPaperID{3308} % *** Enter the WACV Paper ID here
\def\confName{WACV}
\def\confYear{2027}

\title{Entropy-Guided Transformer for Non-Uniform Image Deblurring}

\author{  Cap Dang Xuan Kiet\\
    Nanyang Technological University\\
    Singapore\\
  \texttt{capd0001@e.ntu.edu.sg} \\
 \and
Tat-Jen Cham\\
Nanyang Technological University\\
Singapore\\
  \texttt{astjcham@ntu.edu.sg} \\
}

\begin{document}
\maketitle
\begin{abstract}
Many prior-related solutions to blind image deblurring rely on their estimated blur priors to precisely eliminate image blur. However, these methods tend to oversimplify the problem by ignoring spatial variability and the diversity of blur kernels, leading to significant performance drops in real-world scenarios. Recently, some methods have attempted to estimate an independent non-uniform blur kernel distribution by flow-based models at the pixel level, but they overlook the importance of global dependency. More specifically, some parts of images that are texturally rich are more informative than the flat patches, making the information used for the inverse problem not spatially consistent. In this paper, we propose to learn the conditional distribution of a kernel at a position given the distribution of kernels at densely textured patches. We accomplish that by exploiting a transformer-based model to estimate the kernels in an easy-to-hard order. Such order allows our model to prioritize patches that can provide the greatest constraint for possible kernels and achieve the greatest confidence in prediction (\ e.g., densely-textured regions). To accomplish this, we introduce an entropy score, which can reflect the uncertainty of kernel estimation at each pixel. Extensive experiments on standard benchmarks show that our method achieves state-of-the-art performance in both quantitative and qualitative evaluations, with excellent generalization to non-uniform deblurring tasks.
\end{abstract}
    
\section{Introduction}\label{sec:intro}
\begin{figure}
  \centering

    \includegraphics[width=0.8\columnwidth]{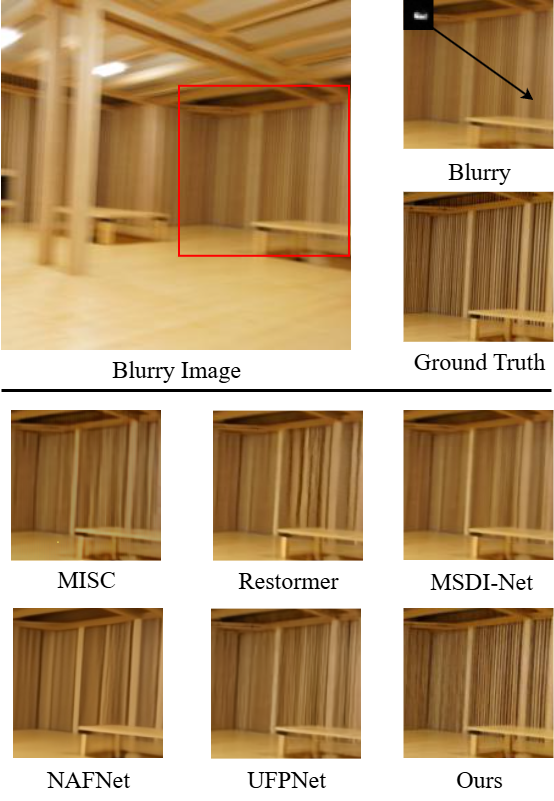}
    
    \caption{The estimated kernel and restored result of the proposed method.}
    \label{fig:realblur_intro}
  
  % \includegraphics[0.02\linewidth]{images/sec3/architecture.drawio.png}
  % \caption{Example of a short caption, which should be centered.}
  % \label{fig:short}
\end{figure}
In real-life photography scenarios, unwanted motions (\eg camera shaking) occurring during the image-capturing process plague the image quality with blur. The diversity and spatial variance of these motions lead to complex degradation, which is challenging to eliminate. Blind image de-blurring is a low-level computer vision task aiming to restore a sharp image by eliminating the blur from its blurry counterpart without knowing the latent degradation. 

In recent years, many approaches have been proposed to overcome the challenges of image de-blurring, which can be divided into two categories. The first one relies on the capability of deep models to reconstruct sharp images directly from blurry observations without utilizing blur priors. To facilitate the optimization of the restoration model, multi-scale architecture  
\citep{chen2022simplebaselinesimagerestoration,cho2021rethinkingcoarsetofineapproachsingle,zamir2021multistageprogressiveimagerestoration,nah2018deepmultiscaleconvolutionalneural,chen2022hinethalfinstancenormalization,park2019multitemporalrecurrentneuralnetworks,zhang2019deepstackedhierarchicalmultipatch,tao2018srndeblur}, generative adversarial models \citet{DeblurGAN,
Kupyn_2019_ICCV,
zhou2021imagerestorationunderdisplaycamera}, transformer-based architectures 
\citep{Tsai2022Stripformer,
tu2022maxim,
Wang_2022_CVPR,
Zamir2021Restormer}, and frequency domain methods \citep{kong2022efficientfrequencydomainbasedtransformers,
xintm2023DeepRFTv2} are exploited. The direct approaches overlook the role of motion priors, even though image blur typically results from the motion of the cameras and objects. Leveraging this information can significantly enhance image de-blurring performance. The second category involves explicitly modeling and estimating the underlying blurring mechanisms (both uniform and non-uniform), and utilizes them to guide the reconstruction process. The uniform degradation models \citep{remoingcamerashake,
NIPS2014_1c1d4df5,
shanhighqualitymotiondeblurring,
Xu2010TwoPhaseKE} assume that the blur kernel is spatial invariant, and the blur process can be expressed as
\begin{equation}
    x = B(y,k) + n
\end{equation}
where $x$ and $y$ are blurry and sharp observations respectively, $B(\cdot,k)$ is the blur operator with kernel $k$, and $n$ denotes noise. Early works use hand-crafted priors from both sharp and blurry observations to constrain the estimated blur, avoiding possible ill-posed problems and simplify the complexity of the blur \citep{shanhighqualitymotiondeblurring,
10.5555/2984093.2984210,
7780549,
6909767}. Pan \etal \citep{xuunatural0} use the $L_{O}$ regularization prior to facilitate the kernel estimation in natural images. Perrone \etal \citep{661187} propose using total variation to estimate sharp images and blur kernels simultaneously. More recently, many deep learning-based spatial variant solutions have been proposed for blur representation learning. One class exploits convolutional neural networks (CNNs) to estimate the blur kernel \citep{8237618,
chakrabarti2016neuralapproachblindmotion,
sun2015learningconvolutionalneuralnetwork,
schuler2014learningdeblur,
10.1007/978-3-031-19797-0_9}. Another class introduces generative models to generate robust blur priors \citep{fang2023self,chen2023hierarchical,fei2023generativediffusionpriorunified}. With the current advances in denoising diffusion models \citep{ho2020denoisingdiffusionprobabilisticmodels}, Xia \etal \citep{xia2023diffirefficientdiffusionmodel} proposed to estimate motion prior and integrate it into the denoising process. UFPNet \citep{fang2023self} estimates pixel-wise spatially variant blur kernels using normalizing flows and introduces such prior to a U-shaped restoration network.

However, the aforementioned methods face significant limitations. In real-world scenarios, blur results from various factors, such as camera motion and object motion. Camera motion often results in global but spatially variant blur, whereas object motion typically causes local blur \citep{zhang2022deepimagedeblurringsurvey}. Consequently, effective blur kernel estimation techniques must account for both global and local dependencies. Early methods relying on spatial invariance and uniform blur fail to capture the complexity of real-world, non-uniform blur. Despite attempts to estimate non-uniform blur kernels using CNNs, the process still stays underconstrained. This is primarily because such approaches overlook the inherently ill-posed nature of kernel estimation. Specifically, a single blurred image can correspond to multiple possible blur kernels, introducing unavoidable uncertainty into the estimation process. The more recent flow-based method \citep{fang2023self} introduces the uncertainty into the pixel-wise non-uniform blur kernel estimation pipeline, but it ignores the global dependency among kernels at different pixels in blurry images.

% Inspired by such observations, we advocate estimating the blur kernel regarding both local and global dependencies. First, we aim to capture the local relationships among the kernels within a region, as the blur kernel at a position should be predicted from the corresponding local texture, not the color pixel itself. Second, inspired masked generative models \citep{he2021maskedautoencodersscalablevision,chang2022maskgit}, we strengthen the global dependency by exploiting a masked transformer-based model to sequentially predict blur kernels. Third, we introduce the entropy score as the confidence score, aiming to specify the easy-to-hard order for the masked auto-regressive model.  

During typical blurring processes, particularly those caused by camera motion, the blur kernels at different parts of the image are strongly correlated in a global sense. However, one of our key insights in this paper is that when attempting to deblur an image, different parts of the image convey different levels of information. Specifically, if an image patch is texturally rich, it will provide the model with more information about the underlying blur kernel than flat patches. So while the information flow in forward blurring may be spatially consistent, the information flow in the inverse process of deblurring is highly non-uniform. A second insight is that since blurring is information-destructive, for a single blurred image, there is a distribution of corresponding sharp images, and more relevantly, a joint spatial distribution of blur kernels. It is harder to learn how to model such a joint distribution of kernels across the entire image, and easier to learn a conditional distribution of a kernel for a single image location, once the kernels for other regions have been established.

Indeed, based on our experimentation, we observe that attempting to simultaneously estimate blur kernels leads to poorer performance. We propose instead to estimate these kernels sequentially. However, instead of attempting to do so in raster order, we will predict which blurred image patches provide the greatest constraints on possible kernels and will therefore lead to the greatest confidence in kernel estimation, and prioritize those first (\eg highly textured patches). More importantly, for subsequent harder-to-estimate blur kernels (\eg for flat patches), their estimation will not only be guided by learned global dependencies, but also past estimates. To accomplish this, we introduce an entropy score to estimate the uncertainty of estimation, to establish the appropriate order for our auto-regressive model. This is broadly related to the approach of MaskGIT \citep{chang2022maskgit}, but our method deals with stochastic estimation in the presence of uncertainty, rather than probabilistic generation. 

%Inspired by the aforementioned observations, we advocate estimating the blur kernel regarding both local and global dependencies. First, we aim to capture the local relationships among the kernels within a region. More specifically, a pixel is just a color representation and does not provide the model enough constraints for accurate kernel prediction. We claim that the correct estimation at a pixel should rely on the local texture of the image area surrounding the pixel. Hence, we attempt to constrain the predicted kernel at not only the pixel level but also the patch level. This brings us to the second insight, if a region is textually rich (e.g. edge-rich region), it can provide the model with more information than flat regions, leading to an easier kernel prediction at such region.  Given the natural global dependency, it is simpler for the model to handle textual-rich regions first and then use the predicted kernels to modelize the kernels at flat regions. Hence, we introduce an auto-regressive model \citep{he2021maskedautoencodersscalablevision,chang2022maskgit} to the process of estimating blur kernels.
%This introduction can help kernel prediction at low-confidence areas(e.g. flat ) with results from higher-confidence areas(e.g. edge-rich). Hence,  knowing the easy-to-hard order is critical in our proposed method. We introduce the entropy score, which can measure the uncertainty of  a predicted distribution, to specify such order for our auto-regressive model.

Our main contributions are threefold:
\begin{itemize}
    \item We propose to estimate the non-uniform motion blur kernels in texturally rich-to-poor order, leveraging the global dependency for more precise kernel estimation and efficient blur elimination  
    \item To further constrain the local dependency of motion blur kernels, we explore the use of loss function at not only the pixel level but also the high level of perceptual for kernel estimation network training. 
    \item To further guide the kernel estimation model with the correct prediction order, we introduce entropy scores, which can illustrate the uncertainty in the prediction of a model at the corresponding positions.
\end{itemize}
\section{Related Work}
\label{sec:relatedworks}
\subsection{Blur Prior-free Methods}

Many methods \citep{
tao2018srndeblur,
chen2022hinethalfinstancenormalization,
park2019multitemporalrecurrentneuralnetworks,
zhang2019deepstackedhierarchicalmultipatch,
DeblurGAN,
Kupyn_2019_ICCV,
zhou2021imagerestorationunderdisplaycamera,
Tsai2022Stripformer,
tu2022maxim,
Wang_2022_CVPR,
Zamir2021Restormer,
kong2022efficientfrequencydomainbasedtransformers,
xintm2023DeepRFTv2} attempt to restore the blurred image without explicitly examining the underlying blur prior. These methods rely on the power of deep models to directly eliminate blur and reconstruct high-quality images from their corrupted counterparts. To further improve the de-blurring capability, various techniques adopt coarse-to-fine approaches \citep{cho2021rethinkingcoarsetofineapproachsingle,
zamir2021multistageprogressiveimagerestoration,
nah2018deepmultiscaleconvolutionalneural,
tao2018srndeblur,
chen2022hinethalfinstancenormalization,
park2019multitemporalrecurrentneuralnetworks}, generative adversarial models \citep{DeblurGAN,Kupyn_2019_ICCV}, transformer-based restoration models \citep{Tsai2022Stripformer,
tu2022maxim,
Wang_2022_CVPR,
Zamir2021Restormer} or frequency space learning \citep{kong2022efficientfrequencydomainbasedtransformers,
xintm2023DeepRFTv2}. More specifically, MPRNet \citep{zamir2021multistageprogressiveimagerestoration} uses a multi-stage architecture to progressively refine degraded inputs with supervision signals at each stage. HINet \citep{chen2022hinethalfinstancenormalization} introduces the half-instance normalization block to enhance the restoration capability of a multi-scale model. DeblurGAN \citep{DeblurGAN} explores the use of generator-discriminator models in synthesizing clean images from low-quality inputs. Attention in the frequency domain is also exploited in FFTformer \citep{kong2022efficientfrequencydomainbasedtransformers}, which significantly boosts restoration performance. Although progress has been made, the lack of degradation modeling limits the generalizability of these models to real-world scenarios. 
\subsection{Blur Prior-related Methods}
A number of methods \citep{remoingcamerashake,
NIPS2014_1c1d4df5,
10.5555/2984093.2984210,
10.5555/2984093.2984210,
xuunatural0,
7780549,
6909767,
661187,
spectralirregularities,
whyte2012nonuniform,Chen_2025_CVPR} aim to restore blurry images under the guidance of an explicit blur representation. Specifically, they attempt to learn the blur prior and introduce it into the de-blurring process.
%This mechanism facilitates the restoration as the degradation representation is revealed to models.
However, accurately predicting the blur prior is challenging as real motion blur is complex and diverse. Early works use self-designed priors such as heavy-tailed gradient prior \citep{shanhighqualitymotiondeblurring}, hyper-laplacian prior \citep{10.5555/2984093.2984210} or total variation \citep{661187} to constraint the solution space of kernels and overcome the ill-pose problems. \citep{sun2015learningconvolutionalneuralnetwork} proposes using a deep CNN to predict the probabilistic distribution of motion blur at the patch level, allowing for fine-grained analysis of blur variations. To further improve the robustness of kernel estimation models, \citep{fang2023self} adds random Gaussian noise into the blur kernel estimation process, facilitating the model to cope with the inevitable estimation uncertainty. However, these methods emphasize the local dependency and neglect the global dependency of the blur kernels. \citep{mao2024adarevdadaptivepatchexiting} proposes a decoder that gradually disentangles high-level degradation degree and low-level task-related features, learning
blur patterns while maintaining the overall semantics.\citep{Chen_2025_CVPR} uses a transformer-based model to learn the translation and rotation component of the motion. In some diffusion-based models \citep{chen2023hierarchical,
fei2023generativediffusionpriorunified}, the motion priors are estimated and interrogated into the de-noising process.  

\section{Proposed Method}\label{sec:proposed_method}
\begin{figure*}
  \centering

    \includegraphics[width=0.8\linewidth]{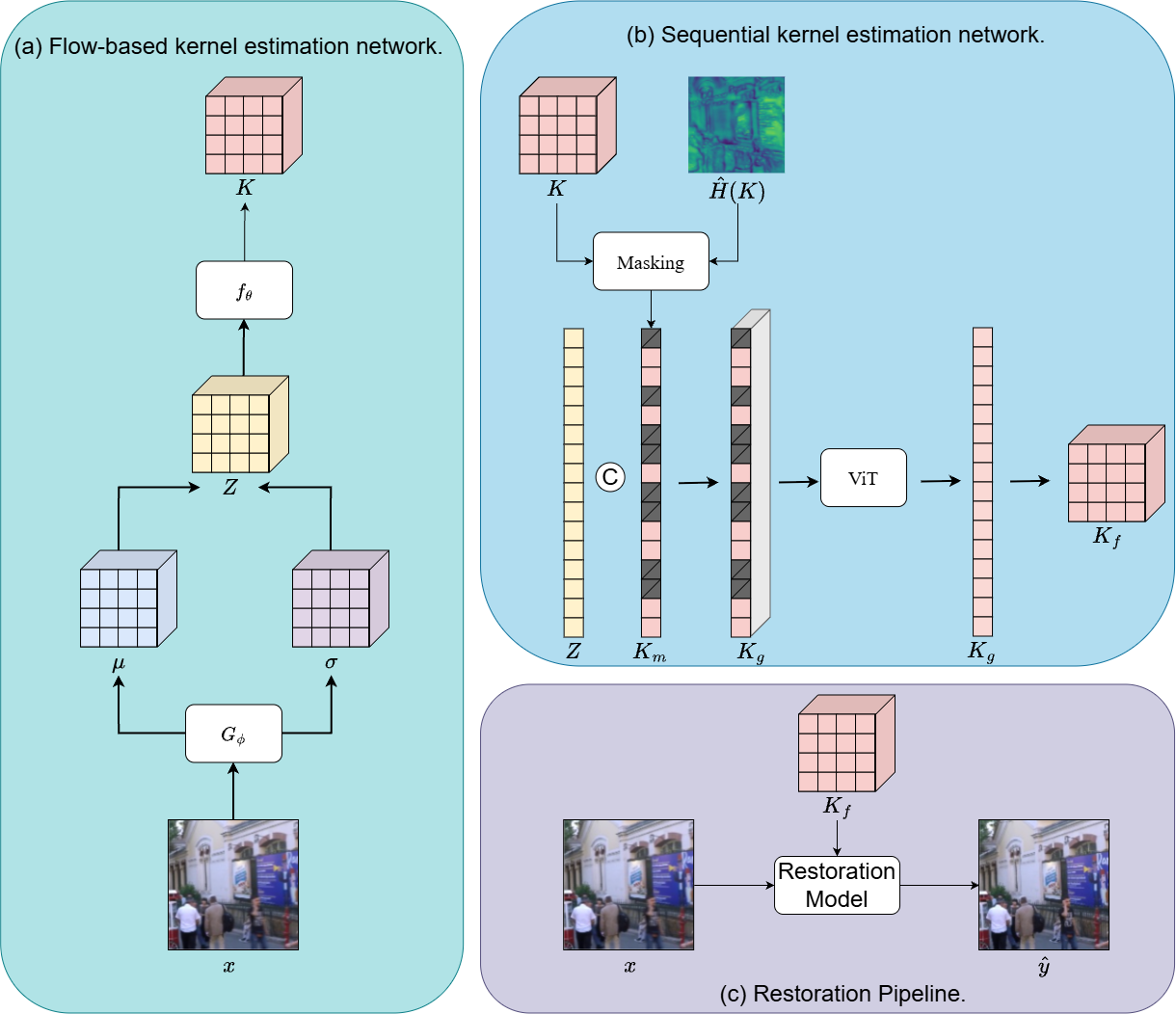}
    
    \caption{Overview of the proposed method for blind image de-blurring. The architecture of (a) the flow-based kernel estimation network, (b) the sequential kernel estimation network, (c) the restoration pipeline.}%the residual restoration network, and (d) the kernel attention module (KAM) \citep{fang2023self}.}
    \label{fig:architecture}
  
  % \includegraphics[0.02\linewidth]{images/sec3/architecture.drawio.png}
  % \caption{Example of a short caption, which should be centered.}
  % \label{fig:short}
\end{figure*}

The architecture of the proposed model is depicted in Fig.\ \ref{fig:architecture}. The pixel-wise blur kernel is first obtained by propagating a blurry input image through the kernel estimation network (shown in Fig.\ \ref{fig:architecture} (a,b)). The blur prior is then integrated into the restoration network, which is illustrated in Fig.\ \ref{fig:architecture} (c). We leverage the simple light-weight U-shaped network NAFNet \citep{chu2022nafssr} with a plug-and-play kernel attention module KAM \citep{fang2023self} as our restoration model. The detailed architecture of the restoration model is presented in the supplementary material.

\subsection{Kernel Estimation with Normalizing Flow} \label{subsec:localinvariance}

\citep{fang2023self} attempts to learn the kernel distribution via normalizing flows \citep{dinh2017densityestimationusingreal}, to overcome the low robustness that many CNN-based methods have encountered \citep{8237618,
chakrabarti2016neuralapproachblindmotion,
sun2015learningconvolutionalneuralnetwork,
schuler2014learningdeblur,
10.1007/978-3-031-19797-0_9}. We adopt this design, using a bijective mapping $f_{\theta}: p(z) \leftrightarrow p(k)$ where $f_{\theta}$ denotes the flow model with parameter $\theta$, $p(k)$ and $p(z)$ represent the kernel and Gaussian distribution, respectively. Given kernel $k\sim p(k)$ and latent vector $z \sim p(z)$, the mapping can be mathematically expressed as
\begin{equation}
k = f_{\theta}(z), z = f^{-1}_{\theta}(k).
\end{equation}
The invertible flow model is trained using the motion kernels simulated from \citep{DeblurGAN} as groundtruth.

The blur generation method proposed in \citep{DeblurGAN} is also applied to sharp images from GoPro \citep{Nah_2017_CVPR} dataset to create a synthesis blur dataset with kernel blur ground truth. For each sharp image, we only synthesize the blur kernels from one fixed random trajectory to ensure global dependency. This dataset is used to train the flow-based kernel estimation model in Sec.\ \ref{subsubsec:flow_based_kenet}. A sample of the dataset is presented in sumplementary material.
\subsection{Sequential Kernel Estimation}
 
\subsubsection{Flow-based Kernel Estimation Network} \label{subsubsec:flow_based_kenet}

 Precisely predicting blur kernels in real-life scenarios is challenging because of the diversity and complexity of motion patterns. Some previous works adopted a variational approach to kernel estimation \citep{10.1007/978-3-031-19797-0_9,fang2023self}, allowing the model to produce more robust results. Likewise, we also incorporate variational modeling into our flow-based kernel estimation framework, adopting the re-parameterization trick used in VAEs \citep{dai2019diagnosingenhancingvaemodels,Kingma_2019}.
%Inspired by \citep{Kingma_2019},
The network first attempts to map the input data to a normal distribution over the latent variables. As shown in Fig.\ \ref{fig:architecture} (a), the model takes the blurry image $x \in \mathbb{R}^{C\times H\times W}$ as input for encoder $G_\phi$ and produces the mean $\mu \in \mathbb{R}^{L \times H\times W}$ and the variance $\sigma^2 \in \mathbb{R}^{L \times H\times W}$ in a pixel-wise manner, where $L=l^{2}$ is the size of the blur kernel. The latent code of the image, denoted as  $Z \in \mathbb{R}^{L \times H\times W}$, can be expressed as
\begin{equation}
    Z = \mu + \alpha \cdot \sigma,
\end{equation}
where $\alpha \in \mathbb{R}^{L \times H\times W} $ is random noise obtained by Gaussian sampling,
\begin{equation}
    \alpha \sim \mathcal{N}(0,I).
\end{equation}
The full collection of kernels throughout the spatial domain is a kernel field represented as a $2D$ array of kernels, denoted by $K \in \mathbb{R}^{L \times H\times W}$. This can be mapped from the latent vector using the pre-trained normalizing flow network $f_{\theta}(\cdot)$ mentioned in Section \ref{subsec:localinvariance} by
\begin{equation}
    K = f_{\theta}(Z).
\end{equation}

In \citep{fang2023self}, the kernels are optimized at the pixel level to adapt to various motion patterns using L1 loss. However, an image pixel contains just an RGB tuple; hence kernels cannot be independently estimated at each pixel location, as they would be under-constrained. Hence, we aim to constrain the learning with the relationships among kernels within a local region. Such relationships capture local dependencies, whereby neighboring kernels are the same or similar but allow more variation between kernels at pixels further apart. To help limit the local under-constrained problem, we compute a perceptual loss \citep{johnson2016perceptuallossesrealtimestyle} between the original blurred image and a re-blurred version (blurring the sharp image via the estimated kernels), attempting to make the high-level features of the blur kernel closer to the real observations. The loss function can be expressed as
\begin{equation}
    L_{VGG}(x,y) = \sum_{i=1}^{j} \|V_{i}(x) - V_{i}(y \otimes K)\|_{1},
\end{equation}
where $V$ is the pre-trained VGG16 \citep{simonyan2015deepconvolutionalnetworkslargescale}, $y$ denotes sharp image, $V_{i}$ is the map feature after the $i$-th convolution layer, $\otimes$ represents the blur operator, and $j$ is the deepest layer used.
%To encourage the deep network $G$ to capture more local textures, we increase the size of receptive fields by increasing the kernel size of convolution layers.
We only calculate the loss of the shallow layers to allow for global variance.

To ensure the re-blurred images are close to the blurry images and the estimated kernels are close to real ones, we also used L1 loss between blurry and re-blurred counterparts, and also between the predicted blur kernel and its ground truth $k_{gt}$:
\begin{equation}
    L_{SS}(x,y) = \|x - (y \otimes K) \|_{1} + \|k_{gt} -K\|_{1}.
\end{equation}
The total kernel estimation loss is given by
\begin{equation}
    L_{KE} = \frac{1}{N}\sum_{n=1}^{N}(\lambda L_{VGG}(x_{n},y_{n}) + L_{SS}(x_{n},y_{n})),
    \label{eq:ke_loss}
\end{equation}
where $N$ denotes the total number of training samples and $\lambda$ is set to $0.01$.
\subsubsection{Sequential Kernel Estimation Network} \label{subsubsec:sequential_kenet}

The image blur caused by camera motion has global dependencies, which constrains the relationship of kernels across the whole image. In our method, we want to rely on these dependencies to estimate accurate blur kernels, even in regions where the blur may be locally ambiguous.
%Image areas with more textures contain richer information compared to flat areas.
Intuitively, in texturally rich areas, the ill-posed nature of the blur kernel estimation problem tends to be less pronounced, allowing the network to have greater confidence in its predictions. Due to the difficulty of learning to model the joint distribution of kernels, it is preferable for the model to estimate the kernels at these regions first, rather than attempting to simultaneously estimate kernels across all locations. We adopt a sequential estimation approach, whereby the framework is trained to predict the image regions where it has greater confidence in kernel estimation and prioritize their estimation. Subsequently, the kernels for less confident regions are estimated but also guided by previously estimated kernels, leveraging a conditional distribution setting that is easier to learn. 
 
%the kernels estimated in texturally rich areas guide the estimation process in flat areas.
We start with an estimated blur kernel field $K$ from the flow-based network, which proves to achieve good results at edged areas. Our algorithm runs as follows:
% the entropy scores of kernels in edge-rich areas are lower than those in edge-poor areas.
    
1.\ \textbf{Masking.} We obtain a masked kernel field $K_{m}\in \mathbb{R}^{L \times H\times W} $ by masking $n = \beta H W$ kernels in $K$, where $\beta \in [0,1]$ is a hyperparameter determining the level of masking. The mask $M\in \mathbb{R}^{L \times H\times W}$ is expressed as,
    \begin{equation}
      M_{i,j} =
        \begin{cases}
          \textbf{1} & \text{if } \hat{H}_{i,j}(K) < \text{sorted}_{i,j}(\hat{H}(K))[n]\\
          \textbf{0} & \text{otherwise}
        \end{cases},       
    \end{equation}
where $\hat{H}_{i,j}(K)$ is the confidence score of the kernel at ($i$-th,$j$-th) pixel $(i\in [0,H)$ and $j\in [0,W))$, and $M_{i,j} \in \mathbb{R}^{L\times 1 \times 1}$ is the value of $M$ at that position. We will use entropy scores to express confidence, as described later in Sec.\ \ref{subsubsec:entropy}. The masked blur kernel field is then obtained by
\begin{equation}
    K_{m} = K \odot M.
\end{equation}

2.\ \textbf{Latent feature mixing.}
If we directly use $K_{m}$ as input in the transformer model, the global dependency would not be attained as the information in the masked positions is concealed. Also, the kernel at one position should be constrained not only by kernels at other positions but also by the image latent feature at that one position. Hence, the latent code of the whole image $Z$ is concatenated channel wise to $K_{m}$, 
\begin{equation}
    K_{g} = concat(K_{m},Z), K_{g} \in \mathbb{R}^{2L \times H\times W}.
    \label{eq:latent_mixing}
\end{equation}

3.\ \textbf{Prediction.} The transformer model takes $K_{g}$ as input and predicts the blur kernels at masked positions, effectively using latent features at corresponding positions and previously estimated kernels from unmasked positions. Positional Embedding (PE) is also integrated. The final output of the model is denoted as $K_{f} \in \mathbb{R}^{L \times H\times W}$. We exploited the vision transformer as our backbone model, but during inference, to reduce latency, we perform a single forward pass instead of iterative unmasking.

\subsubsection{Entropy Score} \label{subsubsec:entropy}
By definition, entropy is a measure of uncertainty associated with a probability distribution. Hence, the entropy of the blur kernel distribution indicates the confidence of the kernel estimation model. To calculate the entropy of the blur kernel distribution, we implement Proposition 1.

\textbf{Proposition 1} (following \citep{ihara,Ao_Li_2022}). \textit{Given a bijective and differentiable mapping $f: R^{d} \leftrightarrow R^{d}$. Let $K$ be random variable defined  on $R^{d}$ and $Z=f(K)$. The entropy H can be calculated as}
\begin{equation} \label{eq:pro1}
    H(K) = H(Z) + \int p(Z)log(|det\frac{\partial f^{-1}(Z)}{\partial(Z)}|)dZ,
\end{equation}
\textit{where $p(Z)$ is the distribution of $Z$.}

Therefore given a data set $K = \{k_{1}, k_{2}, ..., k_{N}\}$ and a flow model $z_{i} = f(k_{i})$, where $z_i$ is Gaussian, from Eq. \ref{eq:pro1} we can construct an entropy estimator of $K$ as
\begin{equation} 
    \hat{H}(K) = \hat{H}(Z) + \frac{1}{N}\sum_{i=1}^{N}log(|det\frac{\partial f^{-1}(z_{i})}{\partial(z_{i})}|),
\label{eq:entropy}
\end{equation}
where $\hat{H}$ is an entropy of $Z = \{z_{1},z_{2},...,z_{n}\}$. 

Implementing Eq. \ref{eq:entropy} in our setting, the Jacobian matrix of the second operand can be easily estimated using the forward process of the normalizing flow model $f(\cdot)$. Because $Z$ is Gaussian, the first operand can also be derived as
\begin{equation}
    \hat{H}(Z) = \frac{d}{2}(1+ln(2\pi)) + \frac{1}{2}ln|\sigma|.
\end{equation}
% where $\sigma$ is the variance of Z.

\subsection{Model Training}

The training process of the entire model has 4 steps. (I) Train the normalizing flow model $f_\theta$ mapping a Gaussian distribution to a motion blur kernel distribution (Sec.\ \ref{subsec:localinvariance}). (II) Train the flow-based kernel estimation model (Sec.\ \ref{subsubsec:flow_based_kenet}) with the loss of function presented in Eq.\ \ref{eq:ke_loss}. (III) Train the sequential kernel estimation network. We adopt the training scheme from \citep{he2021maskedautoencodersscalablevision}. (IV) Use the PSNR loss and L1 loss between the output $\hat{y}$ and the sharp image $y$ to train the restoration network. The re-blur loss proposed in \citep{fang2023self} is also exploited to make the reblurred image $\hat{x}$ closer to the real blurry input $x$. The final loss of the restoration model can be expressed as
\begin{equation}
    L_{deblur} = ||y-\hat{y}||_{1} + L_{PSNR}(\hat{y},y) + \gamma L_{reblur}(\hat{x},x),
\end{equation}
where $\gamma$ is set to $0.1$.
\section{Experiments}\label{sec:proposed_method}
% \usepackage{multirow}
% \usepackage{multirow}

\begin{table}[!t]
\centering
\resizebox{\linewidth}{!}{
\begin{tabular}{l|cc|cc|cc|c}
\hline
\multicolumn{1}{c|}{}                         & \multicolumn{2}{c|}{GoPro}                                  & \multicolumn{2}{c|}{HIDE}                                   & \multicolumn{2}{c|}{Average}   & \#Params                           \\
\multicolumn{1}{c|}{Method} & PSNR                         & SSIM                         & PSNR                         & SSIM                         & PSNR                         & SSIM     &M           \\ \hline
DeepDeblur \citep{wang2017deepdeblurfastonestepblurry}                                    & 29.23                         & 0.916                        & -                            & -                            & -                            & -                           & 11.7 \\
SRN \citep{tao2018srndeblur}                                          & 30.26                        & 0.934                        & 28.36                        & 0.904                        & 29.31                        & 0.919                      & 6.8 \\
DeblurGAN \citep{DeblurGAN}                                    & 28.7                         & 0.858                        & 24.51                        & 0.871                        & 26.61                        & 0.865                      & -  \\
DeblurGAN-v2 \citep{Kupyn_2019_ICCV}                                 & 29.55                        & 0.934                        & 26.61                        & 0.875                        & 28.08                        & 0.905                & 60.9      \\
Restormer \citep{Zamir2021Restormer}                                 & 32.92                        & 0.961                        & 31.22                        & 0.942                        & 32.07                        & 0.952                 & 26.1     \\
SAPHN  \citep{chen2022hinethalfinstancenormalization}                                      & 31.85                        & 0.948                        & 29.98                        & 0.930                         & 30.92                        & 0.939              & -       \\
MIMO-UNet+ \citep{cho2021rethinkingcoarsetofineapproachsingle}                                   & 32.45                        & 0.956                        & 29.99                        & 0.930                         & 31.22                        & 0.943               & 16.1         \\
MPRNet \citep{zamir2021multistageprogressiveimagerestoration}                                        & 32.66                        & 0.958                        & 30.96                        & 0.939                        & 31.81                        & 0.949                  & 20.1      \\
HINet \citep{chen2022hinethalfinstancenormalization}                                         & 32.71                        & 0.959                        & 30.32                        & 0.932                        & 31.52                        & 0.946                    & 88.7    \\
DeepRFT 
\citep{xintm2023DeepRFTv2} & 33.23                        & 0.963                        & 31.42                        & 0.944                        & 32.33                        & 0.954                    & 23.0  \\
Stripformer  \citep{Tsai2022Stripformer}                                 & 33.08                        & 0.962                        & 31.03                        & 0.939                        & 32.06                        & 0.951                     & 20.0   \\
MSDI-Net   \citep{li2022learning}                                   & 32.28                        & 0.934                        & 31.02                        & 0.940                         & 31.65                        & 0.937                   & 135.4    \\
NAFNet \citep{chu2022nafssr}                                        &  33.69 & 0.967                        & 31.32                        & 0.943                        & 32.51                        & 0.955       & 67.9               \\
MAXIM     \citep{tu2022maxim}                                    & 32.83                        & 0.961                        & {\color[HTML]{FF0000} 32.83} & {\color[HTML]{0000FF} 0.956} & 32.83                        &  {\color[HTML]{0000FF} 0.959} & 23.0 \\
UFPNet  \citep{fang2023self}                                      & {34.06} & {\color[HTML]{FF9900} 0.968} & 31.74 & 0.947 &  32.90 & {\color[HTML]{FF9900} 0.958} & 80.3 \\
 
FFTformer \citep{kong2022efficientfrequencydomainbasedtransformers}                                          & {\color[HTML]{0000FF} 34.21}  & {\color[HTML]{0000FF} 0.969} & 31.62                        & 0.945 & {\color[HTML]{FF9900} 32.92} &  0.957 & 16.6 \\ 
MISC \citep{liu2024motionadaptiveseparablecollaborativefilters}                                         & 34.10  & {\color[HTML]{0000FF} 0.969} & 31.66                        & 0.946                        & 32.88 & {\color[HTML]{FF9900} 0.958} & 16.0 \\
MDT \citep{Chen_2025_CVPR} & {\color[HTML]{FF0000} 34.26} & {\color[HTML]{0000FF} 0.969} & {\color[HTML]{FF9900} 31.84} & {\color[HTML]{FF9900} 0.948} & {\color[HTML]{0000FF} 33.05} & {\color[HTML]{0000FF} 0.959} & 14.3 \\
\hline

\textbf{Ours}                                          & {\color[HTML]{FF9900} 34.15}  & {\color[HTML]{FF0000} 0.976} & {\color[HTML]{0000FF} 32.32} & {\color[HTML]{FF0000} 0.966} & {\color[HTML]{FF0000} 33.24} & {\color[HTML]{FF0000} 0.971} & 100.9\\
\end{tabular}}
\caption{The comparison results on GoPro and HIDE, the models are trained only on the GoPro dataset. {\color[HTML]{FF0000} Red}, {\color[HTML]{0000FF} Blue}, and {\color[HTML]{FF9900} Orange} denote the first, second, and third best respectively.}
\label{tab:gopro_hide}

\end{table}

\begin{table}[]
\centering
\resizebox{\columnwidth}{!}{
\begin{tabular}{l|cc|cc|cc}
\hline
\multicolumn{1}{c|}{}                         & \multicolumn{2}{c|}{RealBlur-R}                             & \multicolumn{2}{c|}{RealBlur-J}                             & \multicolumn{2}{c}{Average}                                 \\

\multicolumn{1}{c|}{Method} & PSNR                         & SSIM                         & PSNR                         & SSIM                         & PSNR                         & SSIM                         \\ \hline
DeepDeblur \citep{wang2017deepdeblurfastonestepblurry}                                    & 32.51                        & 0.841                        & 27.87                        & 0.827                        & 30.19                        & 0.834                        \\
SRN \citep{tao2018srndeblur}                                          & 35.66                        & 0.947                        & 28.56                        & 0.867                        & 32.11                        & 0.907                        \\
DeblurGAN \citep{DeblurGAN}                                     & 33.79                        & 0.903                        & 27.97                        & 0.834                        & 30.88                        & 0.869                        \\
DeblurGAN-v2 \citep{Kupyn_2019_ICCV}                              & 35.26                        & 0.944                        & 28.70                        & 0.866                        & 31.98                        & 0.905                        \\
Restormer \citep{Zamir2021Restormer}                                    & 36.19                        & 0.957                        & 28.96                        & 0.879                        & 32.58                        & 0.918                        \\
MIMO-UNet+ \citep{cho2021rethinkingcoarsetofineapproachsingle}                                    & 35.54                        & 0.947                        & 27.63                        & 0.837                        & 31.59                        & 0.892                        \\
MPRNet \citep{zamir2021multistageprogressiveimagerestoration}                                       & 35.99                        & 0.952                        & 28.70                        & 0.873                        & 32.35                        & 0.913                        \\
HINet \citep{chen2022hinethalfinstancenormalization}                                        & 35.75                        & 0.949                        & 28.17                        & 0.849                        & 31.96                        & 0.899                        \\
DeepRFT 
\citep{xintm2023DeepRFTv2}& 35.86                        & 0.950                        & 28.97                        & 0.884                        & 32.42                        & 0.917                        \\
Stripformer \citep{Tsai2022Stripformer}                                   & 36.07                        & 0.952                        & 28.82                        & 0.876                        & 32.45                        & 0.914                        \\
MSDI-Net \citep{li2022learning}                                     & 35.88                        & 0.952                        & 28.59                        & 0.869                        & 32.24                        & 0.911                        \\
NAFNet \citep{chu2022nafssr}                                       & 35.50                        & 0.953                        & 28.32                        & 0.857                        & 31.91                        & 0.905                        \\
Uformer-B \citep{Wang_2022_CVPR}                                    & {\color[HTML]{FF9900} 36.19} & {\color[HTML]{0000FF} 0.956} & {\color[HTML]{000000} 29.09} & {\color[HTML]{0000FF} 0.886} & 32.64                        & {\color[HTML]{0000FF} 0.921} \\
UFPNet \citep{fang2023self}                                        & {\color[HTML]{0000FF} 36.25} & {\color[HTML]{FF9900} 0.953} & {\color[HTML]{0000FF} 29.87} & {\color[HTML]{FF9900} 0.884} & {\color[HTML]{0000FF} 33.06} & {\color[HTML]{FF9900} 0.919} \\
FFTformer \citep{kong2022efficientfrequencydomainbasedtransformers} & 33.66 & 0.948 & 25.71 & 0.851 & 29.69 & 0.900 \\
MISC   \citep{liu2024motionadaptiveseparablecollaborativefilters}                                       & {\color[HTML]{FF0000} 36.26} & {\color[HTML]{FF0000} 0.957} & {\color[HTML]{FF9900} 29.35} & {\color[HTML]{0000FF} 0.886} & {\color[HTML]{FF9900} 32.81} & {\color[HTML]{FF0000} 0.922} \\
MDT \citep{Chen_2025_CVPR} & 34.37 & 0.948 & 26.35 & 0.855 & 30.36 & 0.902 \\
\hline
Ours                                          & {\color[HTML]{0000FF} 36.25} & {\color[HTML]{FF0000} 0.957} & {\color[HTML]{FF0000} 29.90} & {\color[HTML]{FF0000} 0.888} & {\color[HTML]{FF0000} 33.08} & {\color[HTML]{FF0000} 0.923} \\%64\\

\end{tabular}
}
\caption{The comparison results on RealBlur, the models are trained on GoPro dataset. {\color[HTML]{FF0000} Red}, {\color[HTML]{0000FF} Blue}, and {\color[HTML]{FF9900} Orange} denote the first, second, and third best respectively.}
\label{tab:realblur}
\end{table}

% \usepackage{multirow}

\begin{figure*}[t]
  \centering

    \includegraphics[width=\linewidth]{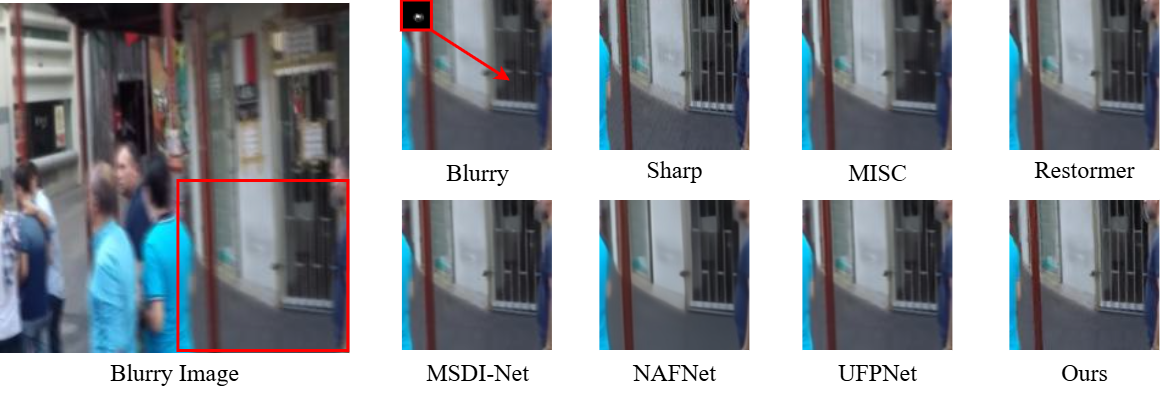}
    
    \caption{Quanlitative comparison on GoPro dataset. From left to right: blurry image, sharp image, MISC, Restormer, MSDI-Net, NAFNet, UFPNet and ours. The estimated blur kernel is shown on the left-top of the blurry image.}
    \label{fig:gopro_quanl}
  
  % \includegraphics[0.02\linewidth]{images/sec3/architecture.drawio.png}
  % \caption{Example of a short caption, which should be centered.}
  % \label{fig:short}
\end{figure*}

\begin{figure*}[t]
  \centering

    \includegraphics[width=\linewidth]{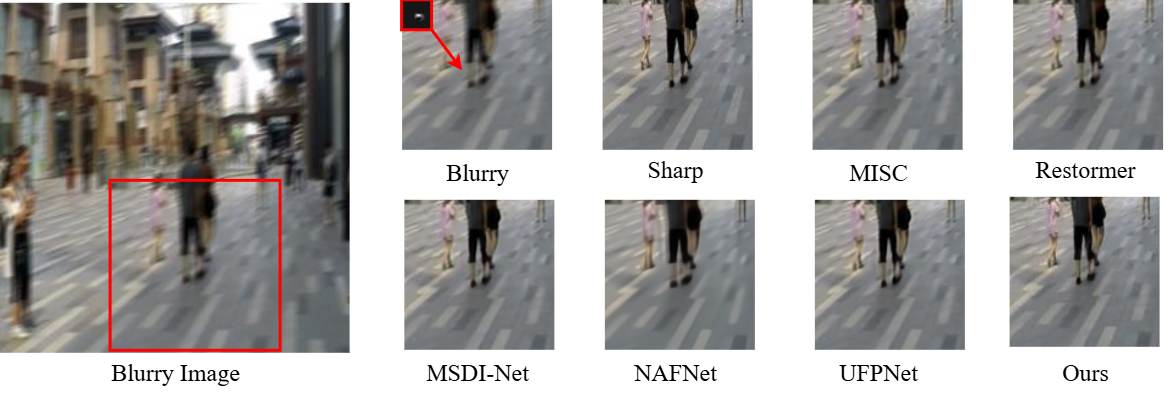}
    
    \caption{Qualitative comparison on HIDE dataset.  From left to right: blurry image, sharp image, MISC, Restormer, MSDI-Net, NAFNet, UFPNet and ours. The estimated blur kernel is shown on the left-top of the blurry image.}
    \label{fig:hide_quanl}
  
  % \includegraphics[0.02\linewidth]{images/sec3/architecture.drawio.png}
  % \caption{Example of a short caption, which should be centered.}
  % \label{fig:short}
\end{figure*}

\begin{figure*}[t]
  \centering

    \includegraphics[width=\linewidth]{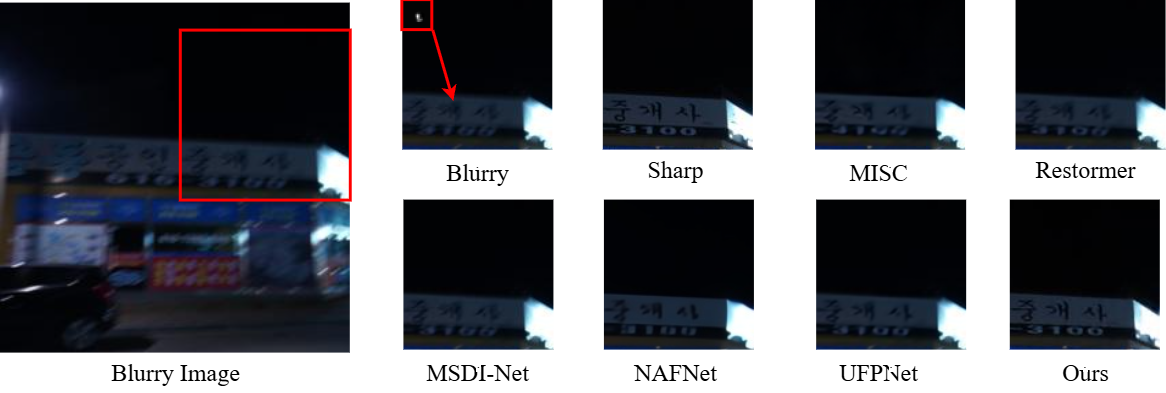}
    
    \caption{Qualitative comparison on RealBlur-J dataset. From left to right: blurry image, sharp image, MISC, Restormer, MSDI-Net, NAFNet, UFPNet and ours. The estimated blur kernel is shown on the left-top of the blurry image.}
    \label{fig:realblur_quanl}
  
  % \includegraphics[0.02\linewidth]{images/sec3/architecture.drawio.png}
  % \caption{Example of a short caption, which should be centered.}
  % \label{fig:short}
\end{figure*}
% \usepackage{multirow}

\subsection{Datasets and Metrics} \label{subsec:dataset_metric}
Our experiments were conducted with three widely used datasets: GoPro \citep{Nah_2017_CVPR}, HIDE \citep{HAdeblur}, and RealBlur \citep{rim_2020_ECCV}. GoPro dataset consists of 2,103 pairs of blurry and sharp images for training and  1,111 pairs for testing. RealBlur provides 3,758 pairs for training and 980 pairs for testing. HIDE has 2,025 images for testing. Following the previous works \citep{xintm2023DeepRFTv2}, we trained on GoPro dataset and (1) tested on GoPro and HIDE datasets; (2) tested on RealBlur dataset.
Same as previous works, PSNR and SSIM are used as evaluation metrics. 
During the training, we used the Adam optimizer \citep{kingma2017adammethodstochasticoptimization} with $\beta_{1}=0.9$ and $\beta_{2}=0.96$ and learning rate $0.001$ to train 400k iterations of input with size $256\times 256$. The batch size is set to $64$. All experiments were implemented in PyTorch with 2xA100 GPUs.
Due to the page limit, the additional details of model implementation are presented in supplementary material.

\subsection{Comparison with State-of-the-Art Methods}

We compare our method with several de-blurring methods which can be categorized into blur-prior free \citep{wang2017deepdeblurfastonestepblurry,
tao2018srndeblur,
DeblurGAN,
Kupyn_2019_ICCV,
Zamir2021Restormer,
suin2020spatiallyattentivepatchhierarchicalnetworkadaptive,
cho2021rethinkingcoarsetofineapproachsingle,
zamir2021multistageprogressiveimagerestoration,
chen2022hinethalfinstancenormalization,
xintm2023DeepRFTv2,
Tsai2022Stripformer,
li2022learning,
chu2022nafssr,
tu2022maxim} and blur-prior related \citep{fang2023self,liu2024motionadaptiveseparablecollaborativefilters}. The reported results are cited directly from the papers or reproduced through released models.

\noindent\textbf{Quantitative comparison.} Table \ \ref{tab:gopro_hide} illustrates the quantitative comparison of our method with other SOTA methods on GoPro and HIDE  datasets. The comparison on RealBlur is shown in Table \ \ref{tab:realblur}.  Compared to the blur-prior free methods, the PSNR gain of our method over the latest method FFTformer \citep{kong2022efficientfrequencydomainbasedtransformers} is $0.66dB$ on HIDE  dataset. With GoPro, our method achieved comparable results.  It is notable that with a more realistic dataset, RealBlur, our method achieved significant improvements. This proves that our method can handle complex real-world motion blur. Compared with blur-prior related methods such as UFPNet \citep{fang2023self} and MISC network \citep{liu2024motionadaptiveseparablecollaborativefilters}, our method proves to be more effective on GoPro and HIDE. On other datasets, the performance is significantly higher than UFPNet. More quantitative results and overhead comparison results are presented in the supplementary material.

\noindent\textbf{Qualitative comparison.} We have compared our method with different methods in terms of visual quality. The results are depicted in Figures \ \ref{fig:gopro_quanl}, \ref{fig:realblur_quanl}, and \ref{fig:hide_quanl}. From Figure \ref{fig:gopro_quanl}, our method can restore high-frequency textures and produce sharper edges than other methods (\eg grey iron bars from our results are more similar to the ground truth image than others). With HIDE and RealBlur datasets, the results in Figures \ref{fig:hide_quanl} and \ref{fig:realblur_quanl} respectively show that our model can produce good results in removing motion blur in real images and restoring more natural images.

\subsection{Ablation Studies}
\begin{table}[t]
\centering
\resizebox{\columnwidth}{!}{
\begin{tabular}{c|c|cccc|cc|cc}
\hline
\multicolumn{1}{l|}{\multirow{2}{*}{NAFNet \citep{chu2022nafssr}}} & \multirow{2}{*}{\begin{tabular}[c]{@{}l@{}}KE Method \\ of UFPNet\end{tabular}} & \multicolumn{3}{c}{Proposed KE Method}                                                                                                     &                                   & \multicolumn{2}{c|}{GoPro}                                                                        & \multicolumn{2}{c}{HIDE}                                                                          \\ \cline{3-6}
\multicolumn{1}{l|}{}                                                               &                                                                                 & Base                 & Perceptual Loss      & Feature Mixing (Eq.~\ref{eq:latent_mixing}) & \multicolumn{1}{c|}{Sequential}   & PSNR                                            & SSIM                                            & PSNR                                            & SSIM                                            \\ \hline
$\checkmark$                                  &                                          & \multicolumn{1}{l}{} & \multicolumn{1}{l}{} &                                                                                              &                                   & 33.69                                           & 0.967                                           & 31.32                                           & 0.943                                           \\
$\checkmark$                                  & \multicolumn{1}{c|}{$\checkmark$}        & \multicolumn{1}{l}{} & \multicolumn{1}{l}{} &                                                                                              &                                   & 34.06                                           & 0.968                                           & 31.74                                           & 0.947                                           \\
$\checkmark$                                  &                                          & $\checkmark$         & \multicolumn{1}{l}{} &                                                                                              &                                   & 34.08                                           & 0.969                                           & 31.88                                           & 0.944                                           \\
$\checkmark$                                  &                                          & $\checkmark$         & $\checkmark$         &                                                                                              &                                   & 34.09                                           & 0.969                                           & 31.88                                           & 0.945                                           \\
$\checkmark$                                  & \multicolumn{1}{c|}{}                    & $\checkmark$         & $\checkmark$         & \multicolumn{1}{c}{}                                                                         & \multicolumn{1}{c|}{$\checkmark$} & 34.09                                           & 0.971                                           & 31.92                                           & 0.954   \\

$\checkmark$             &             &         $\checkmark$    & $\checkmark$ & $\checkmark$    & $\checkmark$ & {\color[HTML]{FF0000} 34.15} & {\color[HTML]{FF0000} 0.976} & {\color[HTML]{FF0000} 32.32} & {\color[HTML]{FF0000} 0.966}
\end{tabular}
}
\caption{The ablation studies of de-blurring quantitative results using different kernel estimation methods on benchmark datasets. The models are trained on GoPro and tested on GoPro and HIDE.}
\label{tab:deblur_result_ab}

\end{table}

\begin{figure}[!t]
     \centering
     \begin{subfigure}[]{0.3\columnwidth}
         \centering
         \includegraphics[width=\textwidth]{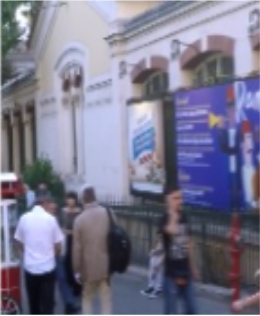}
         \caption{Blurry Image.}
     \end{subfigure}
     \hfill
    \begin{subfigure}[]{0.3\columnwidth}
         \centering
         \includegraphics[width=\textwidth]{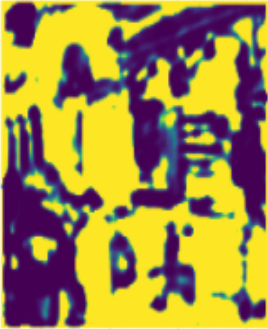}
         \caption{Variance.}
     \end{subfigure}
     \hfill
     \begin{subfigure}[]{0.3\columnwidth}
         \centering
         \includegraphics[width=\textwidth]{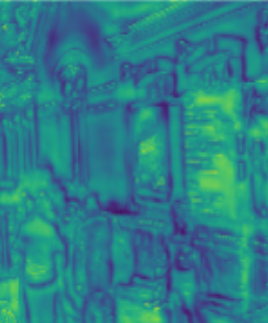}
         \caption{Entropy.}

     \end{subfigure}

        \caption{Visualization of variance and entropy.}
        \label{fig:entropy_visualization}
\end{figure}

\noindent\textbf{De-blurring capability.} To demonstrate the superiority of the proposed components in terms of image de-blurring, we conduct experiments GoPro and HIDE and report the results in Table \ref{tab:deblur_result_ab}. Following the previous work \citep{fang2023self}, we also compare our model with an end-to-end model trained without estimating the blur kernel \citep{chu2022nafssr}. As shown in Table \ref{tab:deblur_result_ab}, the introduction of Perceptual Loss significantly enhances the de-blur capability of the original NAFNet model \citep{chu2022nafssr}. Adding a sequential model improves the backbone model even further on both benchmark datasets. The result also shows that fixing the feature proposed in Eq.~\ref{eq:latent_mixing} helps to improve the performance of the model.

\noindent\textbf{Entropy score.} To demonstrate the improvement of our entropy scores in indicating the uncertainty over variance (which is used in the previous work \citep{fang2023self}), we depict the variance $\sigma$ and entropy maps from a blurry image in Fig.\ \ref{fig:entropy_visualization}. For a fair comparison, we use the official model published by the author to generate the variance map. As shown in Fig.\ \ref{fig:entropy_visualization} (c), the entropy map generated using Eq. \ \ref{eq:entropy} proves to be more precise than the variance map. It is able to highlight the high-confidence areas with low entropy scores (e.g. edges) and low-confidence areas with high entropy scores (e.g., flat patches).

\begin{figure}[t]
     \centering
        \includegraphics[width=\columnwidth]{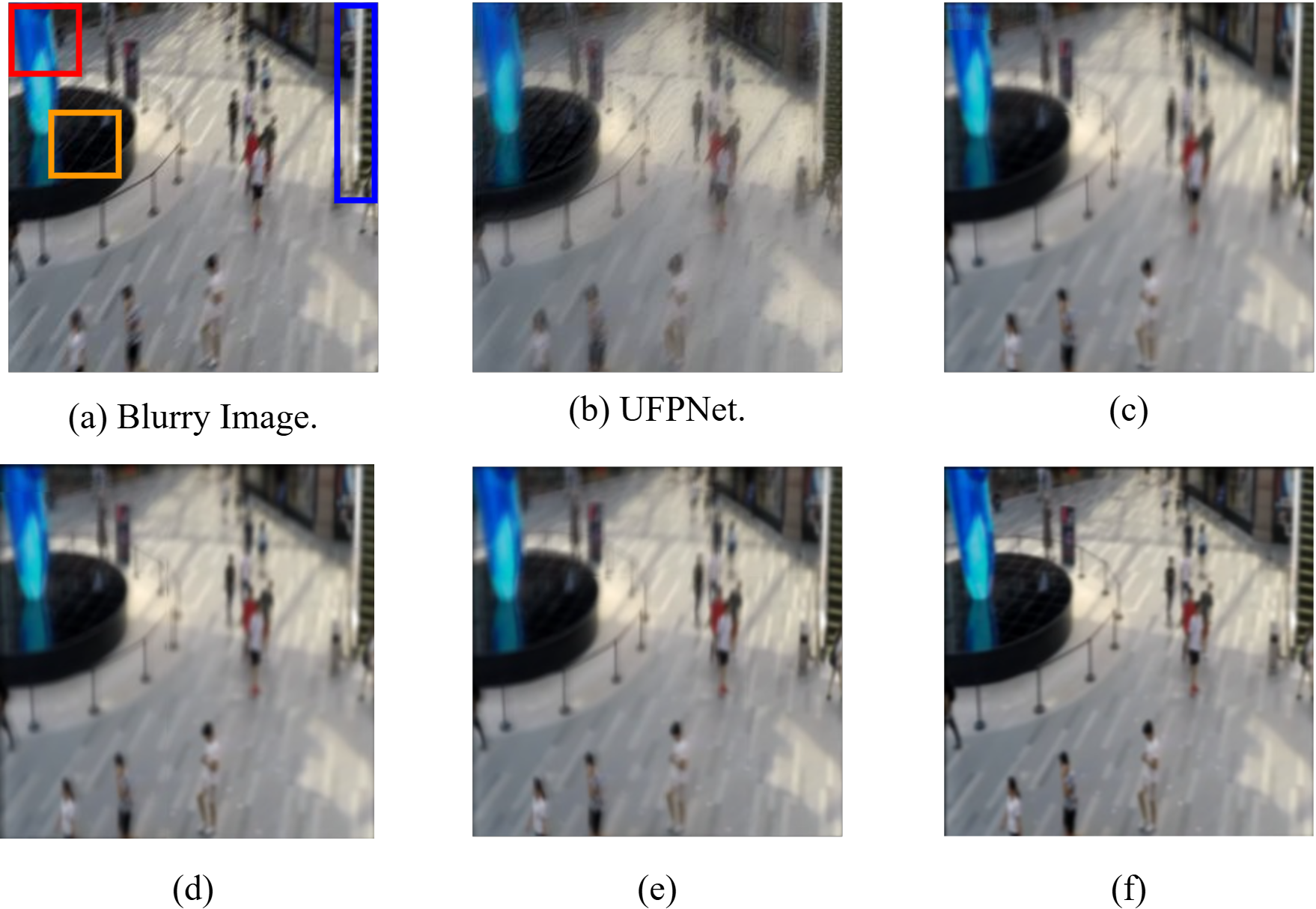}
        \caption{The ablation studies of re-blurring qualitative results using different kernel estimation methods. (c) Result of baseline model. (d) Results of baseline trained with perceptual loss. (e) Result of simultaneous kernel estimation model. (f) Result of sequential kernel estimation model.}
        \label{fig:reblur_result}
\end{figure}

\noindent\textbf{Re-blurring capability.} Synthesis blurry images using the estimated kernels are captured and reported in Fig.\ \ref{fig:reblur_result}. We remove Perceptual Loss training as the baseline model and progressively add each component for comparison. To prove the superiority of estimating kernels in a sequential manner, we have the result of running the kernel estimation model simultaneously. In this setting, masking is not applied. The addition of perceptual loss improves the visual quality (see the {\color[HTML]{0000FF}blue} area in Fig.\ \ref{fig:reblur_result}), showing a more accurate predicted blur kernel. Adding a ViT model can eliminate unwanted artifacts in re-blurring images (see the {\color[HTML]{FF0000}red} area in Fig.\ \ref{fig:reblur_result}). The sequential model proves to be more effective than the simultaneous model, with more similar image texture (see the {\color[HTML]{FF9900}orange} area in Fig.\ \ref{fig:reblur_result}). Additional quantitative results of re-blurring and estimated kernels can be found in the supplementary material.

\noindent\textbf{Prediction orders.}
To demonstrate the superiority in performance of predicting kernels sequentially with entropy score, we conduct a comparison with other orders and report in Tab. ~\ref{tab:pred_order}. We report the test results on GoPro and HIDE datasets, showing that the proposed order achieves at least $0.2dB$ in PSNR more than other prediction orders.
\begin{table}[]
\centering
\resizebox{\linewidth}{!}{
\begin{tabular}{c|c|c|c|c|c}\hline

Prediction Order & Random                     & Raster                   & Simultaneous  & Sequential w/ Variance           & Sequential w/ Entropy   \\ \hline
Avg PSNR         & \multicolumn{1}{c|}{32.29} & \multicolumn{1}{c|}{32.91}& \multicolumn{1}{c|}{33.05} & \multicolumn{1}{c|}{33.07} & \multicolumn{1}{c}{33.24}
\end{tabular}}
\caption{Comparison with other prediction orders.}
\label{tab:pred_order}
\end{table}

\noindent\textbf{Ablation study with $\beta$.} We conduct ablation study on hyper parameter $\beta$ and report the result in Tab. ~\ref{tab:beta}. Our model sets $\beta=0.7$ as it produces the best results among values of $\beta$.
\begin{table}[]
\centering
\begin{tabular}{c|c|c|c|c|c}
\hline
$\beta$ & 0.1   & 0.2   & 0.5   & 0.7   & 0.9  \\ \hline
Avg PSNR & 32.56 & 32.88 & 33.13 & 33.24 & 32.92
\end{tabular}
\caption{Ablation study with $\beta$.}
\label{tab:beta}
\end{table}

\section{Conclusion}
Our proposed methodology emphasizes the limitations of simultaneous kernel estimation, advocating for an approach that prioritizes the most informative patches first. By leveraging entropy scores to measure estimation uncertainty and adopting a structured order for kernel prediction, our model effectively balances local and global dependencies while addressing the stochastic nature of deblurring. This strategy not only enhances the accuracy of blur kernel estimation but also simplifies the modeling of joint spatial kernel distributions. By focusing on conditional distributions and incorporating insights from techniques like MaskGIT, our approach establishes a robust framework for addressing the complexities of real-world blurring scenarios.

{
\section*{Acknowledgements}

This research is supported by the Ministry of Education, Singapore, under its Academic Research Fund Tier 1 RG107/24.

    \small
    \bibliographystyle{ieeenat_fullname}
    \bibliography{main}
}

\end{document}